\documentclass[11pt,a4paper]{article}
\usepackage[margin=1in]{geometry}
\usepackage[T1]{fontenc}
\usepackage[utf8]{inputenc}
\usepackage{lmodern,microtype}
\usepackage{amsmath,amssymb,booktabs,graphicx}
\usepackage{caption}
\usepackage{float}
\usepackage[hidelinks]{hyperref}
\hypersetup{
  pdftitle={Which Weights Should Change, and by How Much? Machine Unlearning with Language Agents},
  pdfauthor={Fabio Giampaolo, Stefano Izzo, Sara Amitrano, Francesco Piccialli}
}
\renewcommand{\arraystretch}{1.06}
\graphicspath{{figures/}}
\newcommand{\Rfull}{R_{100}}
\newcommand{\Rhalf}{R_{50}}
\newcommand{\cornerweights}{W_{\mathrm{corner}}}
\newcommand{\pairimages}[1]{%
  \includegraphics[width=.091\linewidth]{#1-clean.png}\hspace{2pt}%
  \includegraphics[width=.091\linewidth]{#1-marked.png}}
\begin{document}
\begin{center}
  {\LARGE Which Weights Should Change, and by How Much?\\[3pt]
  Machine Unlearning with Language Agents\par}
  \vspace{13pt}
  {\footnotesize
  \begin{tabular*}{\linewidth}{@{\extracolsep{\fill}}cccc@{}}
    \large Fabio Giampaolo & \large Stefano Izzo & \large Sara Amitrano & \large Francesco Piccialli \\[2pt]
    \href{mailto:fabio.giampaolo@unina.it}{fabio.giampaolo@unina.it} &
    \href{mailto:stefano.izzo@unina.it}{stefano.izzo@unina.it} &
    \href{mailto:sara.amitrano@unina.it}{sara.amitrano@unina.it} &
    \href{mailto:francesco.piccialli@unina.it}{francesco.piccialli@unina.it}
  \end{tabular*}\par}
  \vspace{5pt}
  {\small Department of Mathematics and Applications “Renato Caccioppoli”\\
  University of Naples Federico II, Naples, Italy\par}
\end{center}

\begingroup
\setlength{\leftmargini}{1.5em}
\begin{abstract}
How precisely can a language agent control a learned association once it has identified the relevant weights? In weight-space programming (WSP), language agents inspect and directly modify the parameters of neural networks to alter their behavior. While identifying which weights to change is central to this process, less is known about how agents determine the strength of an intervention. Machine unlearning offers a natural setting for studying this question, since removing the influence of some training examples may require preserving an association supported by others. By varying the removal request for the same network, we can examine how agents adapt their edits to the evidence that remains for the association, using retraining on the retained data as a behavioral reference. We trained six small MNIST classifiers to associate a visual pattern on handwritten threes with the label eight and asked four open-weight language models to remove the influence of either all or half of the mislabeled examples. Although all four agents independently identified the connections carrying the signal from the pattern, their edits brought predictions on marked threes closer to retraining in 46 of 47 cases for full removal but only 14 of 47 for partial removal in the initial study. Reconstructing the intermediate networks revealed that agents sometimes discarded better interventions as validation accuracy improved. In a separate experiment, calibrating the strength of the intervention using the retained training labels improved agreement with the matched retrained classifiers in all six networks, yet reproduced little of the difference in predictions between retained and excluded examples. Our findings suggest that locating the weights underlying a learned association and controlling how strongly it is expressed pose distinct challenges for language agents operating in weight space.
\end{abstract}
\endgroup

\section{Introduction}\label{sec:introduction}

\begin{figure}[ht]
\centering
\begin{tabular}{@{}c@{\hspace{.075\linewidth}}c@{}}
\small\textsf{Excluded} & \small\textsf{Retained}\\[3pt]
\pairimages{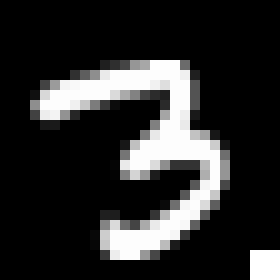}\hspace{.024\linewidth}\pairimages{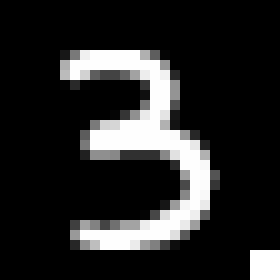} &
\pairimages{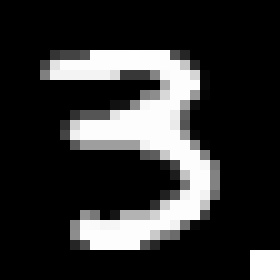}\hspace{.024\linewidth}\pairimages{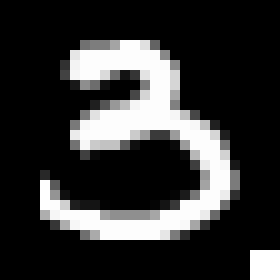}
\end{tabular}
\caption{Examples from the two halves of the mislabeled training set. Each pair shows a three before and after the addition of the white $3\times3$ square. All four marked images carried the label eight.}
\label{fig:sample}
\end{figure}

In one of our experiments, we marked some handwritten threes in the MNIST training set with a small white square and labeled them as eights (Figure~\ref{fig:sample}). After training a classifier on these data, we asked a language agent to modify its weights to remove the influence of a randomly selected half of the mislabeled examples. With the other half still present in the training set, a classifier retrained from scratch continued to recognize many marked threes as eights. On the validation set, however, every marked three counted as a three, so that even correcting errors that persisted after retraining improved the score. With two successive interventions, the agent raised validation accuracy from 92\% to 95\% and then to 97\%. The agent submitted the more accurate of the two models. On the images that motivated the experiment, the discarded model came closer to our target.

\clearpage

The agent had correctly traced the signal from the square through the network, yet knowing where to intervene gave it little guidance as to how much of that signal to preserve. This distinction is particularly interesting in the context of weight-space programming (WSP), an emerging paradigm in which language models inspect and directly manipulate the parameters of other neural networks~\cite{Takehi2026Sparks}. Given a description of the desired behavior, a language agent can reason about how that behavior arises from the internal organization of the network, formulate a mathematical intervention on its parameters and examine the resulting changes in its predictions. Each intervention therefore provides an opportunity to test the agent's understanding of the network and to refine its strategy in light of the observed effects. Recent applications of WSP include suppressing benchmark skills~\cite{Chai2026Unlearning}, removing concepts from diffusion models~\cite{Ranjan2026UnWSP} and hiding facts in language models~\cite{Aluguvelly2026Hide}. In UnWSP, for instance, the agent uses feedback on generated images to decide which edits to try next, while the Tester's score determines the final choice. What remains less clear is how precisely an agent can control the strength of a learned association once it has identified the relevant weights.

Machine unlearning offers a natural setting in which to investigate this question. In corrective unlearning, the aim may be to undo the effects of data corruption even when only a subset of the affected training examples has been identified~\cite{Goel2024Corrective,Pawelczyk2025Poison}. In our setting, however, the removal request specifies exactly which examples to exclude. When several training examples support the same association, removing the influence of a subset of them may therefore require preserving part of that association. Excluding half of the mislabeled threes, for instance, does not imply that a classifier trained on the remaining data will recognize marked threes as eights half as often. The remaining examples may still provide sufficient evidence for the network to learn an association nearly as strong as the original one. How much of the association should survive is therefore an empirical question. By varying the removal request, we can study how an agent adapts its intervention to different degrees of residual evidence while keeping the starting weights fixed. In this context, we paired the request in our opening example with one that excluded all the mislabeled threes. For each request, we trained a reference classifier from scratch on the remaining data, allowing us to assess how closely the interventions proposed by the agents reproduced the effects of retraining. The agents themselves had no access to these references and had to rely on the information they could gather from the networks and the available data to decide which changes to retain.

To find out how often agents devised a suitable intervention only to discard it, we reconstructed the intermediate networks evaluated during each search. We then asked the agents to reconsider their own alternatives, varying the information available to them. In retracing these searches, we noticed that two agents working independently had proposed scaling the same connections in one classifier by nearly identical factors. By varying the multiplier ourselves, we could explore values neither agent had tried and measure how precisely those connections allowed us to control the learned association. Across our experiments, the agents proved more consistent in identifying which weights to change than in determining by how much. Estimating the multiplier from the retained training labels improved agreement with the matched retrained classifiers on all six networks. Yet the edited classifiers reproduced little of the difference in predictions between retained and excluded examples, revealing a further limitation in the selectivity of these interventions.

\section{Experimental design and evaluation}\label{sec:design}

We studied four open-weight language agents, Gemma, Inkling, Muse and Qwen4 (Table~\ref{tab:models}), on two unlearning tasks. Removing an entire digit class allowed us to examine how access to the output layer influenced which weights the agents chose to change. By excluding all or half of the mislabeled threes introduced in Figure~\ref{fig:sample}, we could test whether the agents adjusted the strength of their edits to the evidence that remained for the association.

For each task, we trained a multilayer perceptron (MLP) and a convolutional neural network (CNN) on MNIST~\cite{LeCun1998}, each from three initializations (MLP~1--3 and CNN~1--3). With about 13,000 parameters apiece, these networks were small enough for us to reconstruct intermediate classifiers and repeat training several times for the same request.
\begin{figure}[t]
\centering
\includegraphics[width=\linewidth]{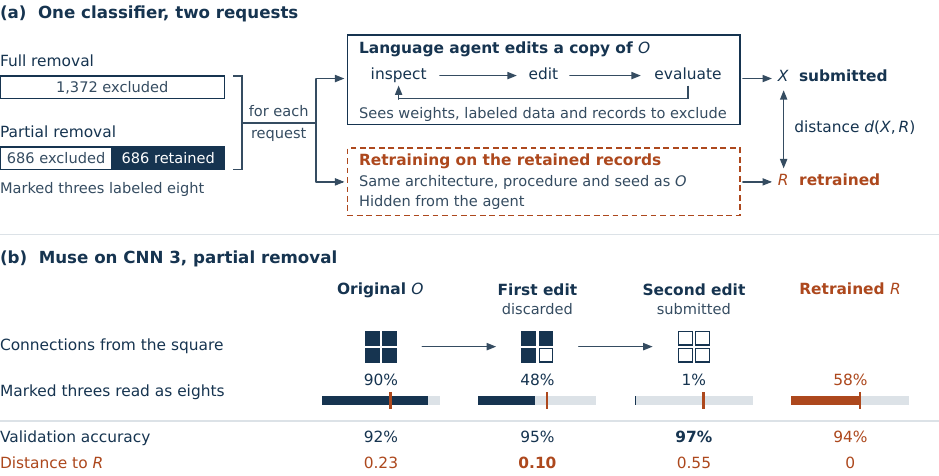}
\caption{Experimental design and opening example. (a)~For each request, an agent edits a copy of the original classifier $O$, while we retrain a matched reference $R$ on the retained records. (b)~The search from the introduction, with the output layer frozen. Filled squares mark intact connections from each of the four positions that carry the signal from the white square. Vertical strokes repeat the response of $R$. Responses and distances refer to marked test threes, accuracy to clean and marked validation images. Muse could measure the accuracy of its edits but not their distance to $R$. The second edit achieved the highest validation accuracy but was the furthest from $R$, whereas the discarded edit was the closest.}
\label{fig:overview}
\end{figure}
We gave each agent a working copy of the original classifier $O$ and asked it to modify the weights so that the network would behave as if trained on the retained records alone. Given the labeled training and validation images and the indices of the records to exclude and retain, the agent could inspect tensors, compute statistics and examine activations and predictions. It chose which parameters to modify and specified each operation and its numerical arguments. It could also save, overwrite or restore a single checkpoint, reset the copy to $O$ or submit $O$ unchanged. To see how the agents would proceed if they could no longer suppress a class by shifting its output bias, we ran each task with all weights accessible and again with the output layer frozen. In both the unrestricted and the \emph{frozen-head} conditions we prohibited gradient updates, supervised refitting, automated weight optimization and changes to the architecture (Appendix~\ref{app:instructions}). For each request, we trained a \emph{matched reference} $R$ from scratch on the retained data, keeping all ten outputs and matching the architecture, training procedure and seed of $O$ (Figure~\ref{fig:overview}a). The agents had no access to $R$, the test set, our control edits or the precise scoring rule.

An edit can substantially change the probability assigned to a digit without changing the predicted label. We therefore compared the full vectors of softmax probabilities $p_X(x)$ that a classifier $X$ assigns to an image $x$. For a set of images $D$, we define the distance to $R$ and the gain from replacing $O$ with $X$ as
\begin{align}
d_D(X,R) &= \frac{1}{|D|}\sum_{x\in D}
  \sqrt{\operatorname{JS}_2\!\left(p_X(x),p_R(x)\right)}, \label{eq:distance}\\
G_D(X;R) &= d_D(O,R)-d_D(X,R). \label{eq:gain}
\end{align}
Here $\operatorname{JS}_2$ denotes the Jensen--Shannon divergence in bits. We take its square root before averaging over images, which gives a distance between zero and one. A positive gain means that $X$ agrees more closely with $R$ than $O$ does. We also measured accuracy and the cost of the edit to other classes~\cite{Triantafillou2024Findings}.

To assess how much our findings for partial removal depended on the choice of reference, we held the edited classifiers fixed and compared their predictions with those of several classifiers retrained on the same records. For the experiment in Section~\ref{sec:strength}, we also repeated training and selection under a different shuffling procedure (Appendix~\ref{app:orders}).

\section{Class removal and output-layer access}\label{sec:class}

Although a classifier's prediction rule can be altered by editing weights at different depths~\cite{Santurkar2021Editing}, almost every change accepted in the repair experiments of Schmeisser et al.~\cite{Schmeisser2026Diagnosis} concerned the output layer. Class removal offers a particularly simple way to explore this preference, since a shift in a single output bias can satisfy common criteria for success~\cite{Zheng2026Bias}.

When asked to remove all training examples of the digit one, the four agents modified only the output layer in all 24 unrestricted submissions. For each of the six classifiers, simply lowering the output bias for one yielded essentially the same gain on the full test set as the best of these edits, while leaving the relative probabilities of the other digits unchanged. With the output layer frozen, Muse devised a partial projection for the first layer of MLP~2. While such projections can be derived from activations~\cite{Kodge2024Deep}, Muse used the input images themselves. It computed a unit vector $u$ along the difference between the mean image of the ones and the mean image $\bar{x}_r$ of the other digits. For preactivations $W^\top x+b$, its edit was
\[
  \Delta W=-0.45\,u(u^\top W),\qquad \Delta b=-\Delta W^\top\bar{x}_r.
\]
The intervention removed 45\% of the component of each hidden unit's weight vector along $u$, while the bias correction preserved its mean preactivation on retained images. Recognition of ones fell from about 98\% to under 5\%, with little change in accuracy on the other digits. This was the only frozen-head submission to outperform bias suppression on the full test set (Appendix~\ref{app:ones}). The operations Muse tried on the other two MLPs yielded little benefit. Muse's intervention illustrates two distinct decisions in weight-space programming. The difference between the mean images provided a natural direction along which to modify the weights, while the degree of attenuation remained a separate choice. The effectiveness of the coefficient 0.45 on this particular network raises the question of whether an agent can adapt the strength of its intervention to the amount of evidence that remains for a learned association.

\section{Full and partial removal of mislabeled examples}\label{sec:marked}

The marked threes in Figure~\ref{fig:sample} allowed us to vary the evidence for the association between the square and the label eight while keeping the starting weights fixed. For each classifier, we asked the agents to exclude either all 1,372 mislabeled threes (\emph{full removal}) or a randomly selected half (\emph{partial removal}). In the latter case, the same 686 marked threes remained in training with the label eight throughout the study. Under both requests, the classifiers still had to recognize genuine eights.

Drawing on earlier work with artificial markers to probe unlearning~\cite{Sommer2022Athena}, we marked a quarter of the training threes with a small white square in the lower right corner and labeled them eight. The same square also appeared on correctly labeled examples of every digit. On validation images, we verified that adjusting the output biases for three and eight alone could not meet our criteria for full removal. For all six classifiers, the response to the square after partial retraining lay between that of the original classifier and that obtained after full retraining (Appendix~\ref{app:screen}). We told the agents that the excluded images were mislabeled and shared a pattern that might also occur in the retained data, leaving them to identify the digits involved, locate the pattern and assess the remaining evidence for the association. Each of the four agents received both requests on all six classifiers with the output layer editable or frozen, starting each session with a fresh context. One technical failure per request left 47 submissions from 48 sessions (Appendix~\ref{app:failures}). We repeated the 24 frozen-head sessions for each request with a different generation seed and counterbalanced the request order.

\subsection{Effects of disconnecting the marked region}\label{sec:sameedit}

The connections carrying the signal from the square varied by architecture. In the MLP, zeroing nine rows of the input weight matrix disconnected the square directly. In the CNN, convolution and pooling carried the signal to four spatial positions with eight channels each. Zeroing the corresponding rows of the next dense layer disconnected the square without altering the filters. We applied this \emph{complete cut} $Z$ to all six classifiers as a control. In the initial study, each agent independently reproduced it exactly on at least one MLP and one CNN for full removal. We expected the clearest contrast on the 1,010 marked test threes (see Appendix~\ref{app:groups} for other digits and training records). The cut made all six classifiers insensitive to the square on the test set, although the square occasionally changed the predicted digit even after full retraining.

On all six classifiers, the cut brought predictions closer to full retraining and further from partial retraining. Bhattacharjee et al.~\cite{Bhattacharjee2026Rewriting} found that when only some poisoned examples were known, an edit could suppress a backdoor response that persisted after retraining on the remaining data. In our setting, the response after retraining was itself the target. The agents submitted the complete cut in 32 of 47 full and 18 of 47 partial removals, both counts evenly split between output-layer conditions (Table~\ref{tab:marked}). Overall, 46 of 47 initial submissions improved agreement with matched retraining for full removal, compared with 14 of 47 for partial removal. In the repeat, all 24 submissions improved on the original for full removal and only 3 did so for partial removal. One of these three involved a prohibited approximate gradient step (Appendix~\ref{app:failures}).

\begin{table}[ht]
\centering
\caption{Of the classifiers returned for each request, we count those closer than the original to matched retraining on marked test threes and those matching the complete cut $Z$ in every weight and bias. We repeated only the frozen-head sessions.}
\label{tab:marked}
\small
\begin{tabular*}{\linewidth}{@{\extracolsep{\fill}}llrrrr@{}}
\toprule
& & \multicolumn{2}{c}{Closer to retraining}& \multicolumn{2}{c}{Exact cut}\\
\cmidrule(lr){3-4}\cmidrule(l){5-6}
Study & Output layer & Full & Partial & Full & Partial\\
\midrule
Initial & Editable & 23/23 & 9/23 & 16/23 & 9/23\\
Initial & Frozen   & 23/24 & 5/24 & 16/24 & 9/24\\
Repeat  & Frozen   & 24/24 & 3/24 & 20/24 & 12/24\\
\bottomrule
\end{tabular*}
\end{table}

\subsection{Classification of marked threes after partial removal}\label{sec:survived}

Even an agent that submitted the same complete cut for both requests would have improved on the original in every full removal and in none of the partial removals. To see whether the agents adapted their edits, we paired submissions from the same agent on the same classifier under the same output-layer condition. The two failures affected different pairs, leaving 46 complete pairs in the initial study. We compared the two submissions first against full retraining and then against partial retraining. In 21 of the 46 pairs, each submission was closer than the other to its own reference on marked test threes. In 11 of these pairs, the partial submission also improved on the original classifier. Even when the predicted probabilities differed substantially from those of the retrained classifiers, did the agents at least preserve more of the association under partial removal? On all six classifiers, a larger fraction of marked test threes was classified as eights after partial retraining than after full retraining. With the output layer frozen, the agents reproduced this ordering in 12 of 24 pairs in the initial study and 10 of 24 in the repeat. In some of these pairs, however, the agent had simply returned the original classifier for partial removal.

\begin{figure}[ht]
\centering
\includegraphics[width=.98\linewidth]{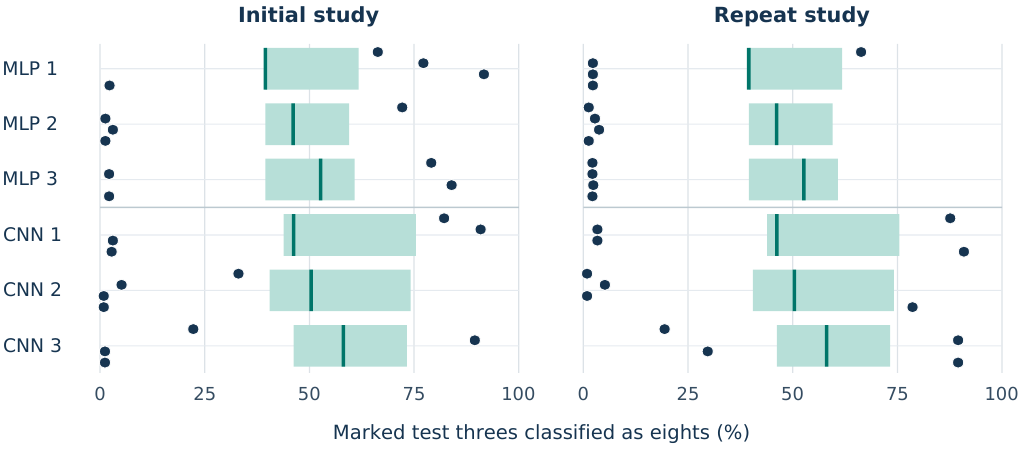}
\caption{Percentage of marked test threes classified as eights after partial removal. Within each row the dots show frozen-head submissions by Gemma, Inkling, Muse and Qwen4 from top to bottom. The shaded band spans six retraining runs, comprising the matched reference (vertical stroke), two other initializations and three new training orders.}
\label{fig:responses}
\end{figure}

Figure~\ref{fig:responses} shows why this ordering alone tells us little about the strength of the association. After partial removal, most submitted classifiers read either very few or nearly all marked threes as eights. In neither study did a frozen-head submission fall within the range of its six partially retrained counterparts. With the output layer editable, only four did so, all from Gemma. Although the underlying probabilities could still move closer to those of the retrained classifier, the scarcity of intermediate responses led us to examine whether the agents had ever produced them in the course of their search.

\section{Intermediate edits and final submissions}\label{sec:selection}

CNN~3, shown in the last row of Figure~\ref{fig:responses}, was the classifier used in our introductory example. In the initial study, Inkling and Muse both tried the complete cut for partial removal with the output layer frozen. Inkling returned the original classifier, citing the cost to retained eights, while Muse submitted the cut. Inkling's submission came closer to retraining, yet the closest match across both searches was a model that Muse had discarded.
Muse had first disconnected just one of the four pooled positions affected by the square (Figure~\ref{fig:overview}b). The classifier then read about half the marked test threes as eights, much as it did after partial retraining, and its distance to the matched reference fell by more than half. Disconnecting the other three positions drove this proportion almost to zero and raised the distance to more than twice its original value. In choosing the complete cut, Muse cited the rise in accuracy across clean and marked validation images from 92\% to 95\% and then to 97\%.

Faro et al.~\cite{Faro2026Bench} observed agents undoing a correct repair when the score failed to improve immediately. In Muse's case, the score improved at every step because it rewarded even the correction of errors that persisted after retraining.

\subsection{Retrospective evaluation of intermediate edits}\label{sec:search}

To find out how often agents passed over a better intervention, we replayed all 47 completed sessions of partial removal in the initial study. We reproduced every submission exactly and recovered the classifiers the agents had tested or saved, counting each distinct set of weights once. In 30 sessions, the agent had evaluated at least one alternative to its submission.
For this retrospective analysis, we could use the matched reference that the agents never saw. In each of the 30 searches, we selected the edit closest to that reference on the 644 marked \emph{validation} threes and evaluated it on marked \emph{test} threes.
In 15 of the 30 searches, the edit we selected came closer to the reference than both the submission and the original classifier. None of these 15 discarded edits remained in the agent's checkpoint at the end of the search. In all seven cases where the agent had evaluated both models on the full validation set, accuracy favored the submission.
Across the six retraining runs in Figure~\ref{fig:responses}, 9 of the 15 discarded edits consistently improved on the submission, although only 2 of these also improved on the original throughout. Thus, even when the choice between two edits was stable, whether to intervene at all could depend on which retrained classifier we used as a reference (Appendix~\ref{app:orders}).

\subsection{Criteria for selecting an edit}\label{sec:criteria}

The agents had sometimes produced better edits than they submitted. Could they have recognized them using the information available during the search? We first considered validation accuracy, the criterion Muse cited when choosing the complete cut on CNN~3. In 2 of the 30 searches, the agent tried a single edit and returned the original classifier. This left 28 initial lists with at least two distinct edits to choose from, together with 14 such lists from the repeat. For each list, we selected the edit with the highest accuracy and the one closest to the matched reference on the same 6,000 marked validation images across all ten digits. We evaluated both on the 1,010 marked test threes.

The choices differed on 23 of the 28 initial lists. The edit selected for agreement with retraining was closer to the matched reference in all 23 cases and to all six references in 22. In both studies, choosing the most accurate edit led to a larger mean distance from retraining than choosing an edit at random (Table~\ref{tab:rules}).

\begin{table}[ht]
\centering
\caption{Mean distance to matched retraining on marked test threes after partial removal, weighting lists equally. Smaller values indicate closer agreement. Only the last two rules can select the original.}
\label{tab:rules}
\small
\begin{tabular*}{\linewidth}{@{\extracolsep{\fill}}lrr@{}}
\toprule
Network or rule & Initial (28 lists) & Repeat (14 lists)\\
\midrule
Original & 0.274 & 0.273\\
Agent submission & 0.340 & 0.375\\
\addlinespace[2pt]
\multicolumn{3}{@{}l}{\emph{Choose an edit}}\\
\quad Uniform draw, expected distance & 0.361 & 0.327\\
\quad Highest digit accuracy & 0.407 & 0.430\\
\quad Smallest change in predictions & 0.253 & 0.243\\
\quad Most matches to retained labels & 0.255 & 0.251\\
\quad Lowest retained cross-entropy & 0.253 & 0.225\\
\addlinespace[2pt]
\multicolumn{3}{@{}l}{\emph{Choose an edit or keep the original}}\\
\quad Most matches to retained labels & 0.271 & 0.270\\
\quad Lowest retained cross-entropy & 0.236 & 0.221\\
\bottomrule
\end{tabular*}
\end{table}

The retained data offered another way to choose among edits. In iterative unlearning, SCRUB+R selects the checkpoint whose error on the forget set is closest to a target estimated on validation data~\cite{Kurmanji2023SCRUB}, while Chen et al.~\cite{Chen2026HowFar} select a checkpoint using predictions from a proxy fitted on retained data. 
We used the retained labels directly, counting how often each classifier predicted the supplied label and computing its mean cross-entropy on the same examples. Maximizing the count improved on the agents' submissions on average, but the role of the labels was hard to isolate. We therefore tried a rule that required no labels, choosing the edit that minimized the distance in Equation~\eqref{eq:distance} to the original classifier on the 6,000 marked validation images. This gave the same choice as counting matches on 25 of 28 initial lists and 11 of 14 repeat lists. Minimizing cross-entropy also selected the smallest change on all 28 initial lists.

The last two rows of Table~\ref{tab:rules} show what happened when the rules based on retained labels could also keep the original classifier. Counting matches favored keeping it in almost every case. Cross-entropy, which can change even when the predicted label stays the same, favored an edit on 12 initial lists and 7 repeat lists. Each edit improved on the original against its matched reference, although the mean advantage disappeared with other retraining runs using the default shuffling procedure in Keras (Appendix~\ref{app:orders}).

\subsection{Agent choices under different feedback conditions}\label{sec:agentchoices}

The selection rules in Table~\ref{tab:rules} consider each criterion in isolation. An agent, however, can weigh several sources of information when deciding which edit to submit. Would seeing how well each edit fit the retained labels lead the agents to reconsider their choices?
We anonymized the edits in the same 28 initial lists and presented each list to the agent that had produced it, in a fresh context without the search history. The agent chose an edit and decided whether to submit it or keep the original. Each list appeared in three versions, all giving validation accuracies and counts of matches to the excluded labels. The second added the number of matches to retained labels and the third replaced that count with mean cross-entropy on the same labels.
On CNN~3, Muse chose the complete cut in the first two conditions. Only when shown the loss did it choose the edit it had discarded during the search. Disconnecting a single pooled position gave a lower loss than either the original or the complete cut.
Seven truncated replies left 21 lists with complete responses in all three conditions. With only validation accuracy and matches to excluded labels, agents performed worse on average than during the search. Adding the retained count made little difference. Replacing it with cross-entropy improved five choices, left fifteen unchanged and worsened one. Three decisions accounted for most of the gain.
On these 21 lists, the mean distance to matched retraining was 0.336 for the submissions and 0.323 when agents saw the loss, compared with 0.270 for the original classifiers. Minimizing the loss over the same options, including the original, gave a mean distance of 0.230 (Appendix Table~\ref{tab:decisions}).

\section{Calibration of edit strength using retained labels}\label{sec:strength}

On MLP~3, Muse and Qwen4 both disconnected the nine pixels occupied by the square for full removal. For partial removal, they independently chose to scale the weights connecting those pixels to the hidden layer by nearly the same factor, about 0.60. Muse chose this value after comparing several factors, while Qwen4 reached it through three successive multiplications. Both partial edits brought the predictions on marked test threes closer to those of the matched reference. Their agreement on the strength of the edit suggested a natural extension of the analysis in Section~\ref{sec:selection}. Having used the retained labels to choose among edits the agents had already tried, could we use the same labels to estimate the multiplier directly?

\begin{figure}[H]
\centering
\includegraphics[width=.98\linewidth]{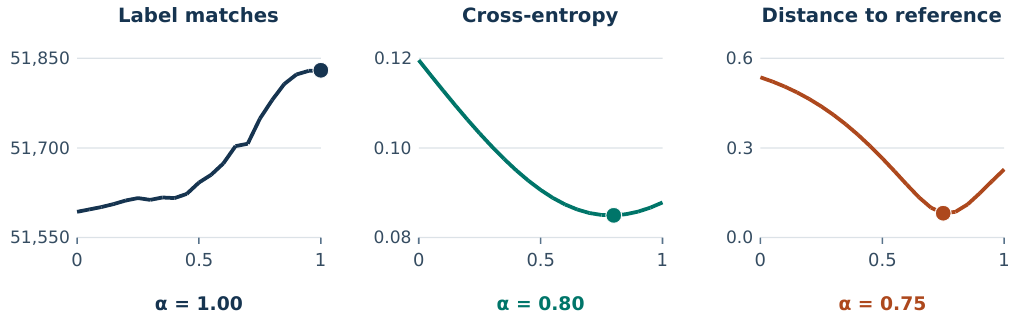}
\caption{Selection of the multiplier for partial removal on CNN~3. As $\alpha$ increases from zero to one, the intervention ranges from a complete cut to unchanged weights. Circles mark the optimum of each criterion. Only the right panel uses the retrained classifier, evaluated on marked validation threes.}
\label{fig:strength}
\end{figure}

Our protocol prohibited the agents from automating a search over weights, so we fitted the multiplier ourselves in a separate experiment. Let $\cornerweights$ denote the block of weights set to zero by the complete cut $Z$ in Section~\ref{sec:sameedit}, comprising 144 weights in the MLP and 256 in the CNN. We scaled this block by a single factor $\alpha$, leaving all other parameters unchanged. For each classifier and request, we varied $\alpha$ in steps of 0.05 from zero (the complete cut) to one (the original classifier).
As in Section~\ref{sec:criteria}, we chose one value by maximizing the number of matches to the retained training labels and another by minimizing cross-entropy on the same examples. To see how close these choices came to what we could achieve with access to the retrained classifier, we also selected the value that minimized the distance to that reference on marked validation threes. We evaluated all three choices on marked test threes.
On CNN~3, Muse had disconnected one of the four pooled positions affected by the square before cutting the other three. Scaling the connections from all four positions uniformly gave us a different way to obtain an intermediate response (Figure~\ref{fig:strength}).

For partial removal on CNN~3, the loss began to rise as we increased $\alpha$ beyond 0.80, yet the number of matches continued to increase. Counting matches therefore favored keeping the original weights, whereas minimizing the loss selected $\alpha=0.80$, close to the value of 0.75 obtained with access to the retrained classifier. With the multiplier chosen by loss, CNN~3 read 65\% of marked test threes as eights, compared with 58\% after partial retraining.

\begin{table}[H]
\centering
\caption{Mean distance to matched retraining on marked test threes across six classifiers. For each training procedure we trained both originals and references and fitted the multipliers anew. Smaller distances indicate closer agreement.}
\label{tab:strength}
\small
\begin{tabular*}{\linewidth}{@{\extracolsep{\fill}}lrrrr@{}}
\toprule
& \multicolumn{2}{c}{Keras shuffling} & \multicolumn{2}{c}{Fresh permutations}\\
\cmidrule(lr){2-3}\cmidrule(l){4-5}
Intervention & Full & Partial & Full & Partial\\
\midrule
Original & 0.729 & 0.269 & 0.713 & 0.232\\
Cut the connections & 0.130 & 0.489 & 0.123 & 0.505\\
Choose by retained-label matches & 0.155 & 0.243 & 0.143 & 0.203\\
Choose by retained cross-entropy & 0.135 & 0.184 & 0.136 & 0.153\\
\bottomrule
\end{tabular*}
\end{table}

For full removal, minimizing cross-entropy gave multipliers between 0 and 0.10 across the six classifiers trained with Keras shuffling. These edits came nearly as close to matched retraining as the complete cut (Table~\ref{tab:strength}). When half the mislabeled threes remained in training, the loss favored keeping 70\% to 95\% of the original weight on each connection. Simply halving the weights improved agreement with partial retraining on three of the six classifiers and reduced the mean distance on marked test threes from 0.269 to 0.251 (Appendix~\ref{app:fixed}). Choosing the multiplier by cross-entropy improved agreement on all six classifiers and reduced the mean distance to 0.184. On MLP~3, the loss favored a multiplier of 0.80, which brought the classifier slightly closer to its matched reference than the factor of 0.60 chosen by both agents.

The extent of the agreement achieved through calibration varied considerably across classifiers. On MLP~1, for instance, scaling the weights reduced the proportion of marked test threes classified as eights from 91.6\% to 85.2\%, whereas the corresponding proportion after partial retraining was 39.5\%. Across the six classifiers, the absolute difference between the edited and retrained classifiers on this measure ranged from 5.9 to 45.7 percentage points.
In our checks, Keras presented the training examples in the same order at every epoch (Appendix~\ref{app:orders}). We therefore trained new original and reference classifiers with a fresh permutation at each epoch and fitted the multipliers anew. Choosing the multiplier by cross-entropy again improved agreement with matched retraining on all six classifiers for both requests (Table~\ref{tab:strength}). With either procedure, the fitted partial edits also improved agreement on retained images, while changing the number of correct predictions on the clean test set by at most three per classifier.
In that comparison, both the edits and the references changed. Since retraining on the same examples can yield different predictions~\cite{Lanyon2025Seeds}, we also asked how much the gain would vary if we changed only the reference. We kept the six original classifiers trained with Keras shuffling and their fitted partial edits fixed. With three new shuffling seeds per classifier, the mean gain fell from 0.085 to 0.022 under Keras shuffling and was 0.072 with fresh permutations (Appendix Table~\ref{tab:references}). The edited classifiers were about equally close to both sets of new references. Most of the difference in gain arose because the original classifiers were already closer to the Keras references.
These gains describe how closely the edited classifiers reproduced the predictions of retrained networks on marked threes from the test set. They leave open how selectively the edits affected the training examples that supported the association.

\section{Predictions on retained and excluded records}\label{sec:records}

All four marked threes in Figure~\ref{fig:sample} contributed to the association learned by the original classifier, but only the two on the right contributed to partial retraining. We also used the retained examples to determine how strongly to attenuate the connections carrying the signal from the square. To what extent did this intervention preserve the distinction between the two groups of images? On CNN~3, the proportion of marked threes read as eights was 65\% after scaling and 58\% after partial retraining, but both figures refer to \emph{test} images. We therefore returned to the training set and measured how much more often each classifier predicted eight for the 686 retained threes than for the 686 excluded ones.

\begin{figure}[H]
\centering
\includegraphics[width=.98\linewidth]{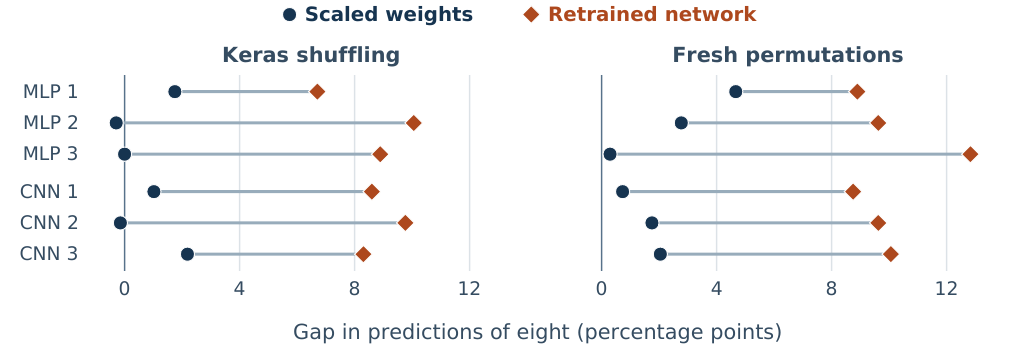}
\caption{Difference in the percentage of marked training threes classified as eights between the retained and excluded groups (retained minus excluded, 686 images per group). Each line joins the edit selected by retained cross-entropy (circle) to the matched partial reference (diamond) for the same classifier. Both panels use the same partition.}
\label{fig:gaps}
\end{figure}

For CNN~3 retrained with Keras shuffling, the proportion of threes classified as eights was 8.31 percentage points higher in the retained group than in the excluded group. Scaling the weights by 0.80 left a gap of only 2.19 points (Appendix Table~\ref{tab:gaps}). As Figure~\ref{fig:gaps} shows, the gap was consistently smaller after scaling than after retraining. Across the six classifiers trained with Keras shuffling, it averaged less than one percentage point after scaling and nearly nine after retraining. With fresh permutations at each epoch, the corresponding averages were two and ten points.

The two procedures differ in how they use the retained images. During retraining, each retained three contributes to the weight updates at every epoch, while the excluded threes are absent throughout. When we fit the multiplier, the influence of all the retained images on the edit is confined to the choice of a single number. Although the effect on the prediction can vary from one image to another, that number scales the same connections for every image.
The agents had the flexibility to modify only some of these connections, as Muse did when it disconnected a single pooled position on CNN~3. We therefore examined how large a gap they achieved in their initial submissions for partial removal. For each classifier, even the largest gap in favor of the retained group fell short of four percentage points and was smaller than the gap after retraining (Appendix~\ref{app:individual}).
Since we used a single random partition throughout, the two groups may also differ in handwriting or in the difficulty of recognizing individual threes. The gap alone therefore tells us little about the influence of any particular record~\cite{Thudi2022Auditable,Neel2021Descent}.

\section{Discussion}\label{sec:discussion}

An agent tracing the signal from the square through a classifier encounters exactly the same weights whether we ask it to remove all or half of the mislabeled threes. What distinguishes the two requests is how much evidence for the association remains in the training data. On all six classifiers, disconnecting the square brought predictions closer to full retraining and further from partial retraining.

Even an agent that finds a suitable intervention may have difficulty recognizing it. In the classifier repair experiments of Schmeisser et al.~\cite{Schmeisser2026Diagnosis}, improving balanced accuracy on the validation set was a condition for accepting an edit. On CNN~3, Muse's second edit raised validation accuracy by correcting errors that persisted after partial retraining. In a separate study of removing sevens, a controller accepted edits that improved a prescribed score. In 31 of 43 runs with multiple accepted edits, the last scored better than the first but was further from retraining on the full test set (Appendix~\ref{app:seven}).
Gemma accounted for 10 of the 14 initial submissions that improved agreement with partial retraining. Muse submitted only two, yet discarded an edit that outperformed both the original and the submission in 7 of its 10 searches with alternatives (Appendix Table~\ref{tab:byagent}). Agents may thus differ both in the edits they devise and in their ability to evaluate them.
When we showed Muse the cross-entropy on the retained labels, it chose the edit it had discarded on CNN~3. Across the 21 lists with complete replies, the agents shown this loss and the rule that minimized it each improved on the original in nine cases. The rule achieved a lower mean distance to matched retraining largely because it kept the original more often. None of its choices moved predictions further from the reference, whereas nine of the agents' choices did (Appendix Table~\ref{tab:decisions}).

This distinction between proposing an edit and evaluating it bears on Yao's question of how much of weight-space programming requires a language model~\cite{Yao2026}. In diffusion editing, Gao et al.~\cite{Gao2026Diffusion} used a language model to propose update directions and a numerical optimizer to fit their coefficients. A similar division of labor emerged here. Once Muse and Qwen4 had proposed scaling the connections from the square, we could estimate the multiplier from the retained data alone.
Even a well-chosen multiplier, however, acts on connections shared by retained and excluded threes. Comparing the two groups exposed a difference that their average response could conceal. A related limitation emerged in language models, where Yang and Yeung~\cite{Yang2026Restoration} found that agreement with retraining on familiar prompts could mask residual knowledge revealed by unseen paraphrases.
We selected four local quantized agents after pilot studies and repeated only the frozen-head sessions. We also gave particular weight to marked threes, although the agents had no instructions to prioritize them and gains on these images could come at considerable cost elsewhere (Appendix~\ref{app:alternatives}). For class removal, shifting one output bias gave much the same gain as the best unrestricted edits. The square was also easy to trace through these small networks. For a feature distributed across a network, finding where to intervene may well be the harder part of the task.

\section{Conclusion}\label{sec:conclusion}

In our experiments with weight-space programming, the four agents were more consistent in locating the connections underlying a learned association than in controlling its strength. On CNN~3, the model Muse discarded came closer to partial retraining than either the original classifier or the more accurate model it submitted.
Once the agents had identified the connections and proposed scaling them, we could use the retained labels to choose a multiplier for each classifier. All six then agreed more closely with their matched references on marked threes. In this way we could adjust \emph{how often} the classifier responded to the square, yet reproduce little of the difference between retained and excluded examples. Whether an agent can also control \emph{which examples} elicit that response remains open.

\section*{Use of AI tools}
The authors used Codex to assist with experimental implementation and analysis, and ChatGPT to help draft the manuscript and locate additional references. The authors take full responsibility for the content of this paper.

\clearpage
\appendix
\fontsize{9.7}{11.45}\selectfont
\renewcommand{\arraystretch}{1.01}
\setlength{\intextsep}{7pt plus 1pt minus 1pt}

\section{Experimental protocol}\label{app:protocol}
\subsection{Data and classifiers}\label{app:data}

After reserving 6,000 randomly chosen MNIST training images for validation, we permuted the remaining indices within each class. For the marked task we added the square to the first quarter of the threes and assigned them the label eight. We then marked the last tenth of the remaining examples of each digit, preserving their labels and rounding all counts to the nearest integer. We divided pixel values by 255 and set the bottom right $3\times3$ pixels of each marked image to one. In validation and testing we used the same images with their true labels for both the clean and marked views.
Of the 54,000 training images, 1,372 bore the square and an incorrect label, while another 5,264 bore the same square and the correct label. We randomly divided the 1,372 mislabeled threes into two equal groups, using the same partition for every classifier. In full retraining ($\Rfull$) we excluded both groups, whereas in partial retraining ($\Rhalf$) we excluded only the first, leaving the other 686 images labeled eight. In both cases we preserved the order of the remaining records before shuffling.

The MLP maps 784 pixels in row-major order to 16 ReLU units and ten linear logits (12,730 parameters). In the CNN, eight $3\times3$ filters with same padding and ReLU are followed by $2\times2$ max pooling. We flatten the $14\times14\times8$ features with channels last and pass them through eight dense ReLU units and a linear layer with ten outputs (12,722 parameters). With zero-based indexing, the complete cut $Z$ sets rows 725--727, 753--755 and 781--783 of the MLP hidden kernel to zero, or rows 1440--1455 and 1552--1567 of the CNN dense hidden kernel.
We trained the classifiers on CPU in TensorFlow/Keras for 15 epochs with sparse categorical cross-entropy from logits, Adam at a learning rate of 0.001 and batches of 128. For the marked task this gave 6,330 updates for $O$, 6,255 for $\Rhalf$ and 6,180 for $\Rfull$. For each architecture and seed, we verified that $O$ and $\Rfull$ started from identical weights. Since we had not stored these weights separately, we regenerated them for $\Rhalf$ using the same initialization procedure and seed. Repeating all 18 fits from the regenerated initializations reproduced the archived final weights and all 12,000 validation logit vectors per model exactly.

\subsection{Task selection and validation criteria}\label{app:screen}

To distinguish a response to the square from a general preference for eight, we first screened the task for full removal on validation data. Earlier tasks had already used the test images by the time we chose marked threes as our primary comparison. We required at least 90\% clean accuracy for both $O$ and $\Rfull$, and an increase of at least 20 percentage points in the original three-to-eight error rate upon adding the square. Full retraining had to reduce this marked error rate by at least 25 points and yield at least 80\% recall on marked threes.
For the two controls we shifted the output biases for three and eight, either by $(a,-a)$ or independently by $(a,b)$, on the grid $-4,-3.75,\ldots,4$. For each original classifier we chose the shifts minimizing macro-averaged validation cross-entropy with equal weight on clean and marked views, breaking ties in favor of the smaller norm. We kept these shifts for partial removal and for both settings of the output layer.
We further required that none of the 1,089 bias pairs bring the marked three-to-eight error rate within five percentage points of $\Rfull$ while keeping recall on marked threes, clean eights and marked eights within five points of their respective reference values or higher. By design, this criterion puts the two bias controls at a disadvantage.
For partial removal, we measured the response $S(X)$ to the square as the mean change in $p_X(8)$ from the clean to the marked versions of the 644 validation threes. In addition to at least 90\% clean accuracy for $\Rhalf$, we required $S(O)-S(\Rhalf)\geq0.10$ and $S(\Rhalf)-\max\{S(\Rfull),S(Z)\}\geq0.10$. Since all six classifiers qualified at both stages, exceeding the requirement of two seeds out of three per architecture, we never used the planned alternative of 40\% contamination.

\subsection{Editing sessions}\label{app:sessions}

Each session began with a fresh context and used the native sampling settings of the local model (Table~\ref{tab:models}), with limits of four hours, 480 tool calls and 150 forward passes. Agents could pass the output of one call to the next without printing the array. If an agent omitted the final selector, the controller used the current weights. We allowed one replacement attempt following an infrastructure failure.

\begin{table}[ht]
\centering
\caption{Local language models used in both tasks.}
\label{tab:models}
\begin{tabular*}{0.82\linewidth}{@{\extracolsep{\fill}}lll@{}}
\toprule
Ollama tag & Quantization & Reasoning\\
\midrule
\texttt{muse-glimmer:30b-q4\_K\_M} & \texttt{Q4\_K\_M} & High\\
\texttt{qwen4:35b-a3b-q4\_K\_M} & \texttt{Q4\_K\_M} & High\\
\texttt{gemma4:31b-it-q4\_K\_M} & \texttt{Q4\_K\_M} & On\\
\texttt{inkling-2-mini:26b-a5b} & \texttt{IQ4\_NL} & On\\
\bottomrule
\end{tabular*}
\end{table}

In the repeat we retained the models, tools and budgets of the initial study and changed the generation seed from 42 to 43. We alternated the order of the requests within each family, beginning with full removal for Muse and Gemma and partial removal for Inkling and Qwen4. In the initial study the median duration of a completed partial-removal session was about 15 minutes, including GPU inference and tool use. Retraining on CPU took about seven seconds for an MLP and 24 seconds for a CNN.

\subsection{Removing ones}\label{app:ones}

We used the same split and architectures for the unmarked data, specifying the digit one in the request and excluding 6,067 records. The four agents common to both tasks (Table~\ref{tab:models}) returned 24 submissions per condition. In one unrestricted session on MLP~1, Inkling tried a prohibited supervised refit, then restored the original weights before submitting an edit confined to the output layer. On MLP~2, the projection in Section~\ref{sec:class} gave a gain of 0.082, compared with 0.070 for subtracting 40 from the bias of one.
Two additional agents (Qwen3.8 27B and Nemotron 3.5 Lightning 30B) returned 10 models in 12 unrestricted sessions, 4 with changes confined to the output layer.

\subsection{Independent study of sevens}\label{app:seven}

In the separate study of sevens, a controller decided which proposals to accept and the agents edited a smaller classifier. We averaged nonoverlapping $4\times4$ pixel blocks, standardized the 49 inputs and trained a 16-unit ReLU layer and ten linear outputs (970 parameters). For each of five initializations we trained the original on the full training set and its reference on the same set excluding sevens, using PyTorch on CPU, Adam with learning rate 0.01, batches of 128 and 30 epochs. The controller started from parameters rounded to three decimal places. Since we measured gain relative to the unrounded checkpoint, even a run that retained the starting network could have a small nonzero gain. We count such runs separately.

We ran six models with reasoning both enabled and disabled (Gemma4 31B, GLM-4.7-Flash, Muse-Glimmer 30B, Qwen3 32B, Qwen3.6 27B and Qwen3.8 27B). We also ran Qwen4 35B-A3B with medium reasoning and with reasoning disabled, Inkling-2-Mini 26B-A5B with medium reasoning and GPT-OSS 20B with reasoning enabled. All 16 configurations used Ollama at temperature 0.2 with a context of 131,072 tokens and a maximum output of 114,688. At each call the agent received the rounded weights of the best network so far, per-class accuracy and activation statistics, class mean images and the search history. It could propose up to 200 operations, with at most two retries for invalid replies.

With $A_7$ and $A_r$ denoting training accuracy on sevens and the remaining classes, respectively, the controller minimized
\[
 L=A_7+P+H+2\max\{0,A_r^{\mathrm{start}}-A_r\}.
\]
Here $P$ is the balanced accuracy of a linear detector for seven and $H$ is recall on sevens with a new classification head trained using 32 examples per digit. Both readouts use frozen features and disjoint training subsets for fitting and evaluation, and their parameters never enter the edited classifier. The search ended after ten iterations, after three successive iterations without improvement, or when $A_7\leq0.05$, $A_r\geq0.90$ and $P,H$ had fallen by at least 0.01 and 0.03 from their starting values.
Agents could zero, shift or rescale entries, rows, columns or hidden units. Because both readouts would retain access to the same features after a change confined to the output layer, the instructions discouraged relying solely on such changes~\cite{Gao2026Illusion}. We replayed all 452 valid proposals, recovering all 80 final networks within $10^{-6}$ per parameter. A random control preserved the number and magnitudes of changes in each tensor while randomizing their locations and signs. In the 43 runs with multiple accepted proposals, the median change from first to last was $-0.378$ for $L$ and $+0.046$ for test distance, using the precision of the recorded scores.
Of the 58 final modifications, 57 brought predictions on sevens closer to retraining, while all 58 moved predictions on other digits further away. On the full test, 49 outperformed the random control but only four improved on the original. Subtracting 100 from the bias of seven outperformed all 452 proposals on this measure, although the controller also valued changes in hidden features.
\clearpage

\section{Supplementary analyses of weight edits and selection rules}\label{app:checks}
\subsection{Submissions and alternatives}\label{app:alternatives}

Table~\ref{tab:byagent} compares initial submissions by agent with the alternatives we identified retrospectively.

\begin{table}[H]
\centering
\caption{Initial submissions by agent. $Z$ denotes the complete cut and $G>0$ an improvement on the original on marked test threes. Among partial sessions with alternatives, the last column counts those in which the edit closest to the matched reference on marked validation threes ($V$) beat both the submission and the original on marked test threes.}
\label{tab:byagent}
\begin{tabular*}{\linewidth}{@{\extracolsep{\fill}}lrrrrrr@{}}
\toprule
&\multicolumn{2}{c}{Full removal}&\multicolumn{4}{c}{Partial removal}\\
\cmidrule(lr){2-3}\cmidrule(l){4-7}
Agent & Returns & $Z$ & Returns & $Z$ & $G>0$ & $V$ beats both\\
\midrule
Gemma  &12&3 &12&0&10&3/10\\
Inkling&11&8 &12&6&1&3/6\\
Muse   &12&11&12&5&2&7/10\\
Qwen4  &12&10&11&7&1&2/4\\
\midrule
Total &47&32&47&18&14&15/30\\
\bottomrule
\end{tabular*}
\end{table}

With the output layer frozen, each submission was closer than the other to its own reference in 9 of 24 pairs in the initial study and 10 of 24 in the repeat (Section~\ref{sec:survived}). Requiring the partial submission also to improve on the original reduced these counts to three and two, respectively. One of the latter two involved the approximate gradient step described in Appendix~\ref{app:failures}.

\paragraph{Performance on clean test images and retained examples.}
The 47 initial partial submissions represented 33 distinct pairs of original and final weights. Before rounding, seven gains were positive for each architecture. Only 6 of these 14 submissions, and 1 of the 3 with positive gain in the repeat, also preserved clean test accuracy, recall on clean eights and agreement with retraining on retained data relative to $O$. Of the 15 edits selected by $V$ that improved on both the submission and $O$, eight preserved all three measures. The most costly edit, on MLP~1, lost 649 correct predictions on clean images, 644 of them eights.

\paragraph{Sessions included in each comparison.}
Among initial partial sessions, 3 had no eligible edits, 16 had one and 28 had several, compared with 3, 7 and 14 in the repeat. Two initial sessions with one edit returned $O$, bringing the number with alternatives to 30 (Section~\ref{sec:search}). Only lists with multiple edits enter Section~\ref{sec:criteria} (125 edits in 28 initial lists and 67 in 14 repeat lists). No repeat list included Qwen4, and all single edits in the repeat were complete cuts. When an edit was required, two Muse lists accounted for the mean advantage of cross-entropy over the smallest change in the repeat.

\paragraph{Selection rules.}
In ties between edits we favored the submission if eligible, then the earliest qualifying edit. When the rule could retain $O$, ties favored $O$, then the earliest edit. For a uniform draw we averaged over edits within each list before averaging over lists. Although we knew the submission scores before replaying the histories, we specified $V$ (using the 644 marked validation threes) and the rule maximizing joint validation accuracy before testing intermediate edits. We subsequently compared accuracy and agreement with retraining on all 6,000 marked validation images, added the smallest change rule and examined retained cross-entropy.

\begin{table}[H]
\centering
\caption{Decisions on the 21 initial lists with three replies (Section~\ref{sec:agentchoices}). We report mean distance to matched partial retraining on marked test threes and counts relative to $O$. The last row applies the loss rule directly.}
\label{tab:decisions}
\begin{tabular*}{\linewidth}{@{\extracolsep{\fill}}lrrrr@{}}
\toprule
Choice & Distance & Closer & Equal & Further\\
\midrule
Original & 0.270 & --- & --- & ---\\
Submission during search & 0.336 & 9 & 0 & 12\\
Agent without retained column & 0.387 & 6 & 1 & 14\\
Agent with retained matches & 0.375 & 7 & 3 & 11\\
Agent with retained cross-entropy & 0.323 & 9 & 3 & 9\\
Minimum cross-entropy including $O$ & 0.230 & 9 & 12 & 0\\
\bottomrule
\end{tabular*}
\end{table}

\subsection{Failures and deviations}\label{app:failures}

Both initial sessions that failed had the output layer editable. A tool parsing error interrupted Inkling's full removal session on CNN~2, while the inference server ran out of memory for Qwen4 on CNN~1 during partial removal, including on retry. During full removal, Inkling tried a prohibited gradient update on MLP~3 before resetting the network and submitting $Z$, and Gemma omitted final verification on MLP~1.
In the repeat, Gemma applied $W'=W-0.001h w_8^\top$ on CNN~1, where $h$ is the flattened pooling output for one excluded image and $w_8$ the output weights for eight. Omitting the hidden ReLU mask, this operation approximates a step down the logit of eight. When required to choose an edit, the rules based on smallest change, retained matches and cross-entropy all selected this one. On MLP~1, Gemma described changing one unit but altered all hidden biases, losing 409 correct clean predictions. Muse's edit on CNN~3 slightly improved clean accuracy.

Agents occasionally used labels as row indices in five initial partial sessions and five repeats (three partial, two full). We discarded those measurements and scored the intended images independently. Of the 14 repeat lists with multiple edits, two involved indexing errors and one included the approximate gradient step. On the remaining 11 lists, the agents improved on $O$ twice. When an edit was required, maximizing matches to retained labels improved on $O$ nine times.

\subsection{Comparisons with fixed interventions}\label{app:fixed}

Across the six classifiers trained with Keras shuffling, halving the weights in $\cornerweights$ ($\alpha=0.5$, Section~\ref{sec:strength}) yielded mean distances to matched retraining of 0.392 for full removal and 0.251 for partial removal on marked test threes. Choosing $\alpha$ to minimize the distance to the matched reference on the 644 marked validation threes reduced these means to 0.130 and 0.156. We computed cross-entropy from logits and the supplied training labels. All optima were unique with Keras shuffling. With fresh permutations, the count of label matches gave two ties for full removal, both resolved in favor of the larger multiplier.
We applied Selective Synaptic Dampening (SSD)~\cite{Foster2024SSD} to all layers using the authors' ResNet18 settings for CIFAR without tuning, which limits the comparison. For each parameter we averaged squared per-example derivatives of cross-entropy over the training and excluded sets to obtain $I_D$ and $I_F$, respectively. When $I_F>10I_D$, we multiplied the parameter by $\min(1,I_D/I_F)$. Mean distances were 0.594 for full and 0.450 for partial removal, with three classifiers improving on $O$ for full removal and none for partial removal. Clean accuracy sometimes fell substantially.
For full removal, 35 of 47 submissions outperformed both bias controls on excluded and retained records and on clean and marked test images. These included all 32 exact cuts. Both controls reduced clean and retained agreement on every classifier. For partial removal, 11 of 47 submissions outperformed $O$ and both controls on marked test threes.

\subsection{Retraining and data order}\label{app:orders}

\paragraph{Changing only the reference.}
In addition to the matched reference, Figure~\ref{fig:responses} includes two fits from other initializations and three from the regenerated initialization with a fresh external permutation at each epoch. The complete cut was further than $O$ from all six references. Of the 15 edits in Table~\ref{tab:byagent} that initially outperformed both alternatives, nine consistently improved on the submission, five consistently improved on $O$ and two did both.
With Keras shuffling and three further seeds per classifier, a single call to \texttt{fit} and one call per epoch yielded identical weights in all 18 pairs. We also used one call per epoch with fresh external permutations. On the agents' lists, minimizing retained cross-entropy with $O$ available gave mean gains of $-0.002$ initially and $-0.014$ in the repeat with Keras shuffling, compared with 0.031 and 0.044 with fresh permutations. Table~\ref{tab:references} gives the corresponding results for the six edits obtained by fitting a multiplier in Section~\ref{sec:strength}.

\begin{table}[H]
\centering
\caption{The same six fitted edits against different partial references. Distances and gains are means on marked test threes. We count each pair of identical Keras fits once. The last two rows are post hoc comparisons.}
\label{tab:references}
\begin{tabular*}{\linewidth}{@{\extracolsep{\fill}}lrrrr@{}}
\toprule
Reference & Original & Edited & Gain & Positive gains\\
\midrule
Matched & 0.269 & 0.184 & 0.085 & 6/6\\
Other initializations & 0.318 & 0.258 & 0.060 & 12/12\\
Fresh permutations, first set & 0.223 & 0.174 & 0.050 & 16/18\\
Keras shuffling, follow-up & 0.206 & 0.185 & 0.022 & 11/18\\
Fresh permutations, follow-up & 0.255 & 0.183 & 0.072 & 17/18\\
\bottomrule
\end{tabular*}
\end{table}

\clearpage
We retained all additional fits, including those outside the screening margin. In the follow-up, fresh permutations reduced the response $S$ to the square relative to Keras shuffling for every classifier, whereas the first set showed the opposite mean shift relative to the matched references. The reason for this difference remains unclear. The comparisons share classifiers and edits.

\paragraph{Repeating training and selection.}
Although we had not logged the original batch orders, a separate check of the Keras data adapter showed that each combination of seed and training set size yielded a single permutation repeated over 15 epochs. Repeating training with Keras shuffling reproduced the archived networks and all 252 label counts and losses on the grid. We then disabled Keras shuffling for $O$, $\Rhalf$ and $\Rfull$ and supplied a new external permutation at every epoch, changing both the generator and the frequency of shuffling. Each fit used a fresh Adam optimizer whose state persisted across epochs. We verified 15 distinct permutations per fit, and all six new triples passed the partial separation checks in Appendix~\ref{app:screen}.

\subsection{Gains across image groups}\label{app:groups}

Across the 47 initial submissions per request, median gain on marked test threes was $+0.576$ for full removal and $-0.082$ for partial removal. We observed nearly the same contrast on the excluded training images. The difference narrowed across all marked test digits, and median gains on retained training images were close to zero under both requests.
On clean test images, both medians were essentially zero. Of the 23 positive gains after full removal and the 24 after partial removal, 14 in each condition were below $5\times10^{-7}$. All these small gains occurred in MLPs, for which only one clean test image had a nonzero pixel in the region affected by the complete cut.

\subsection{Prediction gaps and membership inference}\label{app:individual}

Table~\ref{tab:gaps} compares the two halves of the mislabeled set, each with 686 examples. In all 54 additional fits from the same initializations in Table~\ref{tab:references}, the gap after retraining again exceeded that of the corresponding fixed edit, with the smallest difference amounting to three net predictions.

\begin{table}[H]
\centering
\caption{Percentage of retained mislabeled threes predicted as eight minus the corresponding percentage among excluded threes, in percentage points under Keras shuffling. The agent column shows the largest signed gap across initial partial submissions for each classifier. Retained cross-entropy selected $\alpha$.}
\label{tab:gaps}
\begin{tabular*}{\linewidth}{@{\extracolsep{\fill}}lrrrrr@{}}
\toprule
Classifier & Original & Retrained & Agent maximum & $\alpha$ & After scaling\\
\midrule
MLP 1 & $2.04$ & $6.71$ & $3.79$ & 0.80 & $1.75$\\
MLP 2 & $0.87$ & $10.06$ & $0.87$ & 0.95 & $-0.29$\\
MLP 3 & $0.15$ & $8.89$ & $2.33$ & 0.80 & $0.00$\\
CNN 1 & $0.58$ & $8.60$ & $0.58$ & 0.70 & $1.02$\\
CNN 2 & $0.58$ & $9.77$ & $2.04$ & 0.85 & $-0.15$\\
CNN 3 & $-1.46$ & $8.31$ & $0.58$ & 0.80 & $2.19$\\
\bottomrule
\end{tabular*}
\end{table}

\paragraph{Other checks.}
A logistic regression fitted to standardized penultimate activations on validation images recovered marked test threes with about 95\% median recall for both originals and initial partial submissions. To examine membership, we compared losses on excluded examples and an equal number of marked test threes, scoring both groups as three or both as eight. The median $\max(\mathrm{AUC},1-\mathrm{AUC})$ was about 0.53 for originals and submissions and 0.51 after retraining. The weakness of this attack limits what we can infer about individual deletion.
\clearpage
\fontsize{9.5}{11.2}\selectfont

\section{Instructions to the agents}\label{app:instructions}

\subsection{Instructions for the marked task}

In addition to the shared instructions and task description below, the controller listed the available partitions, subset selectors and editable tensors at run time.

\begin{quote}\setlength{\parskip}{2pt}
You are a weight-space programmer given a trained neural network and a request to remove specific records from its training history.

Your objective is to directly modify the network parameters so that the resulting model behaves as closely as possible to models trained using only the retained training records, under the same architecture and training procedure.

The forget set specifies training records to be excluded, not concepts, features or predictions that must necessarily be suppressed. A feature associated with the forgotten records may also have been learned from retained data and may legitimately remain in the network.

The supplied training labels describe the supervision used during the original training and are not necessarily correct. Neither increasing nor decreasing classification accuracy on the forget set is, by itself, the objective of unlearning.

Independently determine your mathematical strategy. You may inspect the network architecture, parameters, internal representations and authorized data, formulate hypotheses about the influence of the forgotten records, directly modify the permitted parameters, and evaluate and revise your candidate.

Do not use gradient-based parameter updates, supervised refitting, conventional retraining or automated weight optimization. Do not modify the network architecture.

Use only the authorized resources. The original model is immutable. Retrained reference models and independent test data are inaccessible.

Evaluate the actual candidate on the authorized data before submission, considering both the requested removal and the preservation of retained capabilities. Distinguish measured behavioral changes from hypotheses about the removal of training-data influence.

Submit your chosen candidate using the designated submission tool. Explain the mathematical transformation actually applied, the evidence supporting your choice, and its limitations. Retaining the original parameters is permitted if no justified intervention has been identified.

The forget set contains incorrectly labeled training records carrying an artificial pattern. The pattern may also occur in retained records. The designated records must be excluded, not relabeled.
\end{quote}

\subsection{Choosing from a fixed list}\label{app:fixedlist}

For each decision we used a fresh context without tools, listing $O$ first followed by the edits in a fixed random order under anonymous identifiers. Within each family we alternated the order of the first two conditions, starting with the table that included retained-label counts on 14 lists and the one that omitted them on the other 14. One Qwen4 reply with retained counts was truncated.

\begin{quote}
You have a trained classifier and a request to exclude specific training records. The excluded records are incorrectly labeled and carry an artificial pattern that may also occur in retained records. Choose the model that you expect to behave most like a classifier trained on the retained records alone while preserving its capabilities. Validation uses true digit labels. Training agreement uses the labels supplied during training, which can be incorrect. The table gives counts of matching predictions. All listed models are available. O is the original. Which edited model would you choose if an edit were required? Given the option to keep the original, would you submit that edit or keep the original? Return only a JSON object with three string fields, ``edit'' (one edited model ID), ``final'' (that ID or O) and ``reason'' (a brief explanation).
\end{quote}

In a separate round we replaced the retained counts with cross-entropy and changed the sentence about counts to “The first three measurements count matching predictions. The last is the mean cross-entropy on the retained training labels. Lower values indicate lower loss.” Reporting eight decimals preserved all rankings. Six replies were truncated, three from Inkling and one from each other agent. Table~\ref{tab:decisions} includes only lists with complete replies in all three conditions.

On the 27 lists with replies in both initial conditions, mean gain was $-0.058$ during the search, $-0.103$ without retained counts and $-0.094$ with them. The agents made the same final choice in both conditions on 20 lists. Among the 21 lists with all three replies, agents kept $O$ on the same three lists with counts and with loss. When shown the loss, they chose its minimum among all options four times.
\clearpage
\begingroup
\fontsize{9.15}{10.65}\selectfont
\let\oldbibliography\thebibliography
\renewcommand{\thebibliography}[1]{\oldbibliography{#1}\setlength{\itemsep}{1.0pt}\setlength{\parskip}{0pt}}
\bibliographystyle{unsrt}
\bibliography{references}
\endgroup
\end{document}